\pdfoutput=1
\documentclass[letterpaper,twocolumn,10pt]{article}
\usepackage{usenix2019_v3}
\usepackage{xcolor}

\usepackage{tikz}
\graphicspath{{figures/}}
\usepackage{amsmath,amssymb,graphicx,booktabs,tabularx,array,caption,subcaption,placeins,etoolbox,dblfloatfix}

\usepackage[linesnumbered,ruled,vlined]{algorithm2e}

\SetCommentSty{mycommfont}

\usepackage{float}
\floatstyle{plain}
\newfloat{algorithmblock}{tbp}{loa}

\newcommand{\algbar}{{\color{gray!50}\vrule width 0.5pt}}
\newcommand{\algindOne}{\kern0.35em\algbar\kern0.55em}
\newcommand{\algindTwo}{\kern0.35em\algbar\kern0.55em\kern0.35em\algbar\kern0.55em}

\newcommand{\figwide}[1]{\includegraphics[width=\textwidth]{#1.pdf}}

\newcommand{\bpw}{\ensuremath{\mathrm{bpw}}}
\newcommand{\moesuika}{\mbox{MoE-Suika}}

\hypersetup{
  pdftitle={MoE-Suika: Reusing Quantized Draft Weights for Lossless MoE Expert Offloading},
  pdfauthor={Peirui Liu, Jiacheng Liu, Han Yang, Haozhe Wei, Wenfeng Wang, Xiaofeng Hou},
  pdflang={en}
}

\definecolor{AuthorBlue}{HTML}{005B91}
\IfFileExists{T1LinuxLibertineT-TLF.fd}
  {\newcommand{\bylinefamily}{\fontfamily{LinuxLibertineT-TLF}\selectfont}}
  {\newcommand{\bylinefamily}{\rmfamily}}

\newcommand{\authorentry}[2]{%
  \vtop{%
    \hsize=.318\textwidth
    \centering\normalfont\bylinefamily
    \fontsize{11.5}{12}\selectfont #1\par
    \fontsize{9.8}{11.7}\selectfont
    \href{mailto:#2}{\textcolor{AuthorBlue}{#2}}\par
    Shanghai Jiao Tong University\par
    Shanghai, China\par
  }%
}
\newcommand{\authorrow}[3]{%
  \hbox to \textwidth{\hfil#1#2#3\hfil}%
}

\title{MoE-Suika: Reusing Quantized Draft Weights\\
       for Lossless MoE Expert Offloading}
\author{%
  \authorrow
    {\authorentry{Peirui Liu}{lpr2333@sjtu.edu.cn}}
    {\authorentry{Jiacheng Liu}{liujiacheng@sjtu.edu.cn}}
    {\authorentry{Han Yang}{yanghanyh@sjtu.edu.cn}}%
  \vskip 11.3pt
  \authorrow
    {\authorentry{Haozhe Wei}{forgiving@sjtu.edu.cn}}
    {\authorentry{Wenfeng Wang}{wangwenfeng@sjtu.edu.cn}}
    {\authorentry{Xiaofeng Hou\rlap{\hyperlink{correspondence}{\textcolor{black}{\textsuperscript{*}}}}}{hou-xf@cs.sjtu.edu.cn}}%
}
\makeatletter
\renewcommand{\@maketitle}{%
  \vbox to 2.5in{%
    \vskip 6pt
    {\centering\normalfont\bylinefamily
     \fontseries{b}\fontsize{20}{23.5}\selectfont\@title\par}%
    \vskip 11pt
    \@author
    \vfil
  }%
}
\makeatother
\begin{document}
\date{}
\maketitle
\begingroup
  \renewcommand{\thefootnote}{*}%
  \footnotetext[1]{\hypertarget{correspondence}{Xiaofeng Hou is the corresponding author.}}%
\endgroup

\begin{abstract}
Expert offloading lets a GPU serve a mixture-of-experts (MoE) model whose weights exceed device memory, but host-to-device (H2D) transfers over PCIe can limit throughput. Some speculative offloading systems already keep a quantized copy of the model on the GPU to predict expert activations. Independent lossless codecs ignore the information this copy provides about the target weights. We present \moesuika, a system that reuses the resident draft as \emph{side information}. For each missing expert, the host sends only the residual information needed to recover the original weights bit for bit. \moesuika\ uses each weight's quantization code and group scale to predict its native representation. On Qwen3-30B-A3B, the compact layout uses 7.82 bits per target weight, excluding the resident draft. Cache hits avoid transfers but still require restoration. To reduce this cost, \moesuika\ provides a block-parallel layout that reduces median restoration time per Qwen3 expert from 47.4 to 10.3\,$\mu$s ($4.6\times$) on the RTX~5090. A startup probe selects a layout based on link bandwidth, cache capacity, and restoration cost. Across nine model--GPU combinations, \moesuika\ achieves \(1.07\times\)--\(1.51\times\) the complete-request throughput of the fastest baseline in each comparison.
\end{abstract}

\section{Introduction}
\label{sec:intro}

\begin{figure}[!tb]
\centering
\begin{subfigure}{\columnwidth}
  \centering
  \includegraphics[width=\linewidth]{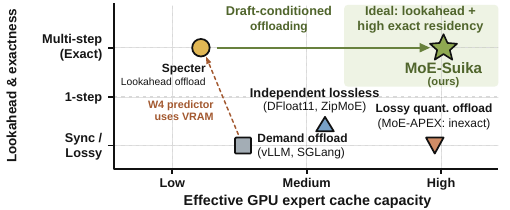}
  \vspace{-12pt}
  \caption{MoE offloading design space.}
  \label{fig:offload_space_a}
\end{subfigure}
\begin{subfigure}{\columnwidth}
  \centering
  \includegraphics[width=\linewidth]{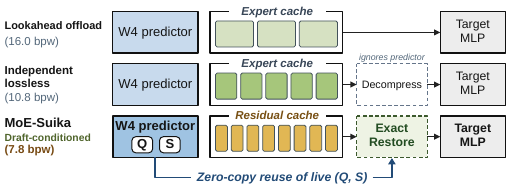}
  \vspace{-16pt}
  \caption{Reusing the resident predictor as side information.}
  \label{fig:offload_space_b}
\end{subfigure}
\vspace{-12pt}
\caption{\textbf{Highlight of \moesuika{}.}
(a)~High lookahead capability and effective GPU cache capacity generally conflict. \moesuika{} breaks this trade-off to achieve both. (b)~By reusing the resident W4 predictor as side information, \moesuika{} compresses exact target experts to just 7.8\,\bpw{}, significantly expanding cache capacity. }
\label{fig:offload_space}
\vspace{-3mm}
\end{figure}

Mixture-of-experts (MoE) models activate few experts per token but require access to the entire expert bank. For instance, Mixtral-8x7B~\cite{jiang2024mixtral} and Qwen3-30B-A3B~\cite{yang2025qwen3} store 84\,GiB and 54\,GiB of expert weights respectively, exceeding typical 24 to 40\,GiB GPU capacities. Memory-constrained deployments must therefore offload cold experts to host memory and cache only a hot working set on the GPU~\cite{eliseev,moeinfinity}. Consequently, host-to-device (H2D) PCIe bandwidth bottlenecks token generation, as invoking an uncached expert stalls the GPU during weight transfer. To mitigate this, modern runtimes predict expert routing to prefetch parameters~\cite{pregated,song2025promoe,fang2026fate}, overlapping PCIe transfers with computation.

Two factors govern offloading performance: \emph{lookahead length} and \emph{expert residency}. Longer lookahead gives the runtime more time to prefetch experts. Speculative systems extend this window by predicting future tokens~\cite{specter,specmoeoff,chen2026spmoe}. SpecMoEOff uses an EAGLE drafter~\cite{specmoeoff}, while SP-MoE exploits draft--target correspondence to predict routing~\cite{chen2026spmoe}. We focus on the design used by Specter~\cite{specter}, which keeps a quantized copy of the target MoE on the GPU. This creates a tension (Figure~\ref{fig:offload_space}): the draft extends lookahead but occupies memory that could otherwise cache target experts. Lower residency leads to more demand misses, making the cost of fetching each missing expert especially important.

To alleviate this tension, an intuitive approach is to combine the resident predictor with independent lossless expert compression (e.g., DFloat11~\cite{dfloat}, ZipMoE~\cite{zipmoe}) to pack more weights into available memory. However, this straightforward pairing is fundamentally flawed due to \emph{representation redundancy}: independent codecs compress target weights using only intra-tensor statistics, completely oblivious to the fact that the GPU-resident predictor already retains a high-fidelity quantized approximation of those exact parameters.

We resolve this tension with \textbf{draft-conditioned offloading}, a cooperative paradigm that repurposes the GPU-resident draft model as shared side information for expert transport. Rather than treating speculative routing and weight offloading as decoupled tasks, our runtime unifies both around a single quantized base. For scheduling, the full-depth base executes speculative rollouts entirely on-device, forecasting multi-layer expert activations. For weight transport, the resident base serves as an aligned prior: because the GPU already holds a coarse parameter scaffold, the host only needs to stream compact conditional residuals to reconstruct native-precision targets during verification. With draft information \(D\) available at both ends, the coding limit for target weights \(W\) shifts to the conditional entropy \(H(W\mid D)\), saving up to the mutual information \(I(W;D)\).

Translating this information-theoretic potential into end-to-end serving acceleration exposes two fundamental system challenges. First, low-bit integer codes (\(Q\)) represent only relative grid indices, whereas physical parameter magnitudes are governed by per-group scale tensors (\(S\)). Because target weights reside in unquantized floating-point space, residual computation cannot operate on discrete indices alone; the decompression codec must anchor residual deltas to active floating-point baselines (\(Q \times S\)) and reconstruct native formats on-the-fly, all while querying live draft memory zero-copy. Second, retaining compressed residuals in device memory introduces a critical \emph{hit--miss restoration asymmetry}: while compact payloads save PCIe bandwidth exclusively on cache misses, compressed experts must be materialized into native scratch buffers on every invocation, including cache hits. On wide interconnects (e.g., PCIe Gen5) or hit-dominated workloads, the sequential decode latency of variable-length entropy streams on hits serializes GPU execution and easily eclipses the transfer savings achieved on misses, causing end-to-end throughput to regress.

To overcome these challenges, we design \moesuika, an integrated speculative offloading system built upon active-scale conditional compression. To address scale divergence, \moesuika\ decomposes target weights into directly preserved mantissa fields and scale-anchored residual deltas, losslessly isolating zero-center bins and GPTQ~\cite{gptq} sign flips while reading live predictor buffers in-place. This compresses target experts down to \textbf{7.82\,\bpw{}} on Qwen3-30B-A3B. To resolve execution asymmetry, \moesuika\ provides dual-mode sidecar formats driven by the same resident draft: a compact entropy layout that minimizes PCIe bytes on narrow links, and a fixed-stride layout that reconstructs weights in parallel via hardware warp ballots. At startup, a lightweight profiler evaluates link bandwidth, cache capacity, and kernel restoration costs to pin only a single matched bank in host DRAM. Finally, to translate these codec primitives into full serving efficiency, \moesuika\ couples residual streaming with bounded lookahead prefetching, event-guarded scratch slot caching, and incremental KV mirroring across both PyTorch/Marlin~\cite{marlin} and native C++/\texttt{llama.cpp} runtimes.

Across nine combinations of three MoE families and three GPUs, \moesuika\ achieves \(1.07\times\)--\(1.51\times\) the throughput of the fastest baseline in each setting. We make three contributions:
\begin{itemize}\setlength{\itemsep}{2pt}\setlength{\parskip}{0pt}\setlength{\topsep}{3pt}
\item \textbf{Lossless expert compression with a resident predictor (\S\ref{sec:representation}).} We formulate active-scale conditional coding over the quantized codes and group scales held by an aligned resident predictor, guaranteeing bit-exact recovery of native expert weights from compact sidecars.
\item \textbf{Dual-mode GPU restoration and startup profiling (\S\ref{sec:codecs}, \S\ref{sec:controller}).} We design two layouts for one conditional predictor. At startup, the system selects one based on the available cache capacity and the measured costs of transfer and restoration.
\item \textbf{Integrated MoE offloading system (\S\ref{sec:runtime}).} We build an end-to-end offloading engine featuring bounded prefetch, event-guarded caching, incremental KV mirroring, and zero-copy backends across three GPU architectures.
\end{itemize}

\section{Background and Motivation}
\label{sec:motivation}

\subsection{Lookahead--Residency Tension}
\label{sec:dilemma}

\begin{figure}[!tb]
\centering
\includegraphics[width=\columnwidth]{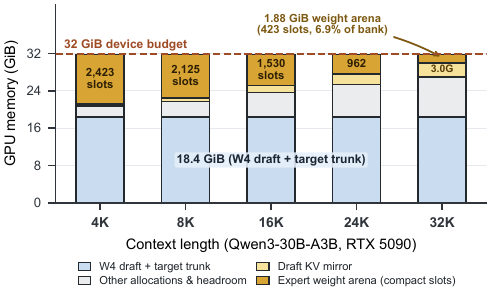}
\vspace{-2mm}
\caption{\textbf{Memory pressure across context lengths on RTX~5090 (32\,GiB cap).}
As context scales from 4K to 32K on Qwen3-30B-A3B, the draft KV mirror and runtime allocations squeeze the compact expert arena from 2,423 down to 423 slots.}
\vspace{-3mm}
\label{fig:memory}
\end{figure}

Autoregressive offloading caches frequently used experts on the GPU~\cite{eliseev}. Once routing reveals a miss, the time left to overlap the transfer with computation can be short. In our models, a single native expert occupies 9--336\,MiB and takes 0.4--14.6\,ms to transfer at 22.4\,GiB/s (Table~\ref{tab:models}). Speculative offloading extends the prefetch window by predicting future routes~\cite{specter,chen2026spmoe}. In Specter~\cite{specter}, the GPU-resident quantized draft competes directly with the expert cache for memory.

Figure~\ref{fig:memory} quantifies this residency squeeze on an RTX~5090 (32\,GiB) serving Qwen3-30B-A3B.
The W4 predictor and target trunk occupy 18.4\,GiB. As context grows from 4K to 32K tokens, the expert pool shrinks from 11.06 to 4.88\,GiB, of which the 32K draft KV mirror alone consumes 3.0\,GiB. The remaining 1.88\,GiB weight arena holds only 423 of 6,144 routed experts in the compact layout (6.9\%), down from 2,423 slots at 4K.
Serving the resident W4 predictor directly degrades quality (e.g., Marlin GPTQ W4 drops Qwen3-30B-A3B HumanEval pass@1 by 2.4 points, from 58.5\% to 56.1\%). Independent codecs such as DFloat11~\cite{dfloat} and ZipMoE~\cite{zipmoe} preserve native weights but do not use the resident draft. On the full Qwen3 expert bank, DFloat11 uses 10.81 bits per weight (Figure~\ref{fig:packet_bpw}).

With aligned draft codes and scales \(D=(Q,S)\) already on the GPU, the host can encode target weights conditionally. We call this \emph{draft-conditioned offloading}. The codec must satisfy
\begin{equation}
\text{restore}_f\big(\text{encode}_f(W;\, D);\, D\big) \equiv W,
\label{eq:exact}
\end{equation}
where $W$ denotes native 16-bit target weights and $f$ is a conditional codec transmitting only fine-grained residuals. To implement this in a serving runtime, we next examine how the statistical structure of $W$ depends on resident codes and scales (\S\ref{sec:side_info}).

\subsection{Scale-Anchored Side Information}
\label{sec:side_info}

\begin{figure}[!tb]
\centering
\includegraphics[width=\columnwidth]{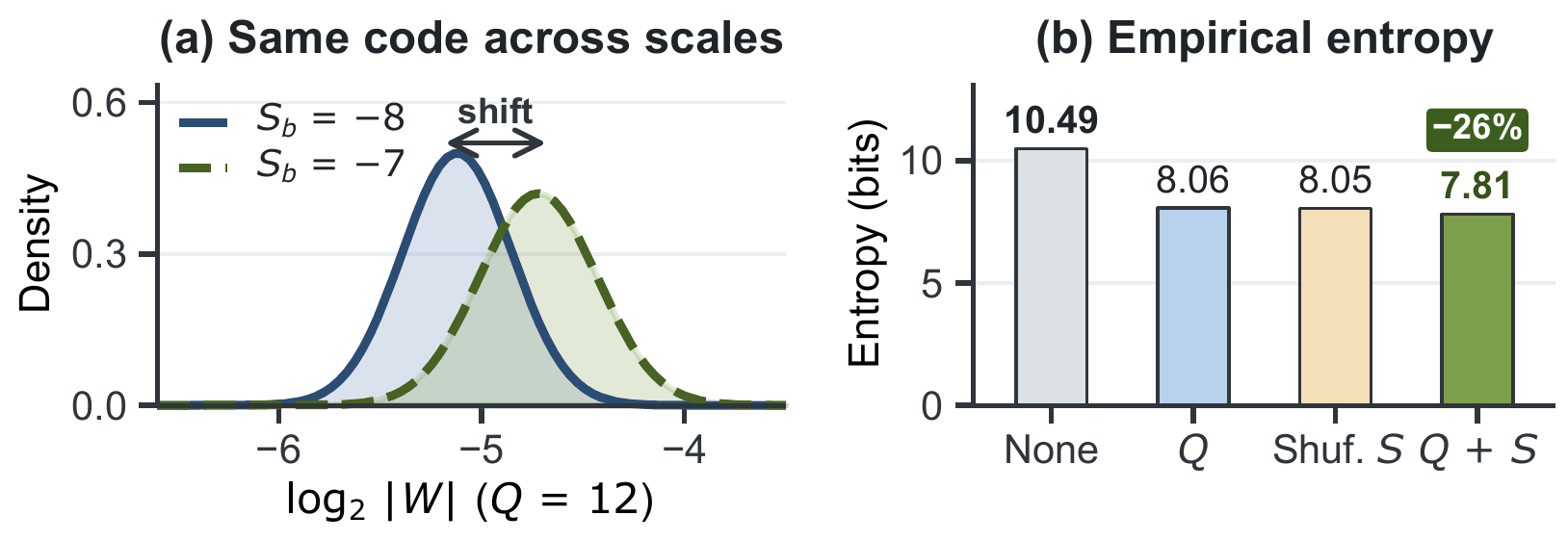}
\vspace{-6mm}
\caption{\textbf{Group scales anchor weight magnitudes.}
(a)~Over 24 sampled Qwen3 experts, magnitudes at $Q=12$ shift across scale bins; (b)~Shuffling raises entropy from 7.81 to 8.05 bits per weight, nearly the code-only value of 8.06.
}
\vspace{-3mm}
\label{fig:information}
\end{figure}

We test whether the group scale provides information about native weight magnitudes beyond what the draft code alone reveals. Fix the draft code at \(Q=12\). Across 24 sampled Qwen3 experts, the target weight magnitudes shift as the group scale moves from exponent bin \(-8\) to bin \(-7\) (Figure~\ref{fig:information}a). The code identifies a position on a quantization grid. Its group scale \(s_{g(i)}\) sets the grid spacing and gives the estimate \(\widehat W_i=(q_i-z)s_{g(i)}\) for zero point \(z\). Together these values carry information about the native sign, exponent, and high mantissa bits. The reduction in entropy is the mutual information between the target \(W\) and its resident codes and scales.
\begin{equation}
  H(W \mid Q, S) = H(W) - I(W; Q, S).
  \label{eq:cond_entropy}
\end{equation}

Figure~\ref{fig:information}b estimates this effect using scale exponent bins \(S_b=\lfloor\log_2 |s|\rfloor\). Empirical entropy falls from 10.49 bits per weight to 8.06 given \(Q\), then to 7.81 given \((Q,S_b)\). Shuffling scale bins within each projection preserves their distribution but breaks their association with individual weights. Entropy rises to 8.05 bits per weight, close to the code-only result. Section~\ref{sec:codecs} reports the actual serialized rates for the full expert bank.

Scale anchoring also concentrates residuals for GPU-parallel decoding. Without \(S\), identical codes span multiple exponents across groups, inflating fixed-stride packets with wider fields or frequent escapes. With \(S\), nearly all weights collapse into a narrow integer offset around \(\hat{W}_i\). This keeps packets compact while preserving fast fixed-stride parallel restoration (\S\ref{sec:representation}, Table~\ref{tab:2x2_ablation}).

\subsection{Hit--Miss Asymmetry of Compressed Caching}
\label{sec:asymmetry}

Caching compressed experts increases residency but introduces execution asymmetry. Every invocation requires GPU restoration before the MLP runs, regardless of cache hits or misses. Conversely, PCIe uploads only occur for absent experts and can overlap with other tasks. Given layout \(f\) with packet size \(b_f\), restore latency \(t_f\), \(U_f\) absent uploads, and \(C\) invocations per token, total serial work scales as \(U_f b_f / B_{\mathrm{PCIe}} + C t_f\). Therefore, a smaller \(b_f\) reduces miss traffic, while a larger \(t_f\) penalizes all \(C\) invocations.

\begin{figure}[!t]
\centering
\includegraphics[width=\columnwidth]{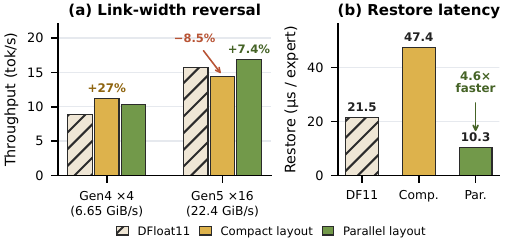}
\vspace{-6mm}
\caption{\textbf{PCIe transfer and GPU restoration costs on Qwen3-30B-A3B (RTX~5090, 32\,GiB cap).}
(a)~End-to-end throughput on PCIe Gen4 $\times$4 and Gen5 $\times$16.
(b)~Median GPU latency to restore one expert.}
\label{fig:asymmetry}
\vspace{-3mm}
\end{figure}

To evaluate when PCIe transfer savings outweigh compressed expert restoration costs, we vary only the PCIe bandwidth from full \texttt{Gen5 \(\times\)16} to \texttt{Gen4 \(\times\)4} on a fixed RTX~5090, keeping the model (Qwen3) and memory cap (32\,GiB) constant (Figure~\ref{fig:asymmetry}a). Compared to DFloat11 (10.81\,\bpw{}), the compact layout (7.82\,\bpw{}) reduces H2D traffic by 48\% and increases throughput by 27\% under the restricted \texttt{Gen4 \(\times\)4} link (8.8 to 11.2\,tok/s). However, at full \texttt{Gen5 \(\times\)16} bandwidth, the compact layout reduces throughput by 8.5\% (15.7 to 14.4\,tok/s) because its higher restoration cost negates the transfer savings.

Single-expert microbenchmarks explain why (Figure~\ref{fig:asymmetry}b). Variable-length codewords force each thread lane to decode one symbol's length before finding the next bit offset. Restoration therefore takes 47.4\,$\mu$s per expert (vs.\ 21.5\,$\mu$s for DFloat11), accumulating across frequent hits. The parallel layout (9.25\,\bpw{}) cuts restore latency by 78\% to 10.3\,$\mu$s (\(4.6\times\) faster) and beats DFloat11 by 7.4\% on \texttt{Gen5 $\times$16} (16.9\,tok/s). On the narrow link, reducing the bytes transferred per miss yields the highest throughput. On the wide link, reducing restoration time matters more because that cost is paid on every expert invocation, including cache hits. The choice of layout therefore depends on both the PCIe link and the workload's cache behavior.

\subsection{Design Requirements}
\label{sec:considerations}
The measurements impose two requirements on draft-conditioned offloading.

\begin{itemize}\setlength{\itemsep}{1.5pt}\setlength{\parskip}{0pt}\setlength{\topsep}{2.5pt}
\item \textbf{R1: Reuse the resident predictor in place.} Read its live codes and scales in their inference layout and recover every native target weight bit for bit.
\item \textbf{R2: Support both transfer- and restoration-limited execution.} From the same predictor, decode a compact layout that saves bytes on misses and a parallel layout that reduces restoration time on every invocation.
\end{itemize}
At startup, \moesuika\ probes the compact layout to predict which layout will deliver higher throughput. It pins only the selected expert bank in host memory and overlaps transfers with computation.

\section{MoE-Suika Design}
\label{sec:design}

\subsection{Architecture Overview}
\label{sec:overview}

\begin{figure}[!tb]
\centering
\includegraphics[width=\columnwidth]{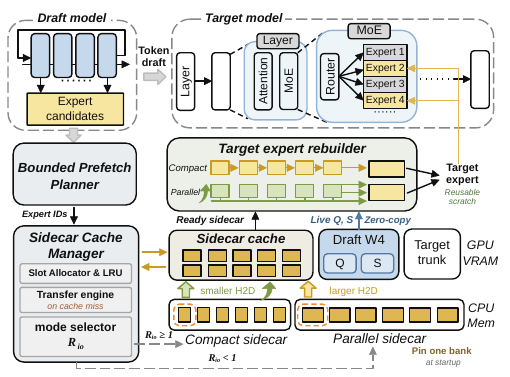}
\caption{\textbf{\moesuika\ system architecture.}
}
\label{fig:overview}
\vspace{-3mm}
\end{figure}

Figure~\ref{fig:overview} follows an expert from draft prediction to target verification. The draft's routing decisions tell the runtime which expert sidecars to prefetch. When the target invokes an expert, the runtime combines its sidecar with the same draft's live codes and scales to recover the native weights. A cache hit skips the PCIe transfer but still requires reconstruction. \moesuika\ binds the sidecars to the draft offline, selects a layout at startup, and uses that layout during inference.

Offline, \moesuika{} encodes each native expert against the aligned codes and scales \((Q,S)\) of the resident W4 predictor and writes two candidate layouts to disk. The compact layout uses variable-length codes to reduce bytes transferred on a cache miss. The parallel layout uses fixed-stride blocks of 256 weights so that GPU threads can restore weights in parallel. We verify bit-exact recovery from both layouts against the native checkpoint.

At server launch, the runtime loads the non-expert \texttt{Target trunk} and \texttt{Draft W4} and reserves static KV pools within the GPU memory cap. The \texttt{Sidecar Cache Manager} then runs a lightweight startup profiler (\S\ref{sec:controller}): using remaining cache slots alongside probed PCIe bandwidth and restore latency ($R_{\mathrm{io}}$), it selects one format and pins \emph{only} that bank in host DRAM, partitioning remaining GPU memory into uniform sidecar slots and a small reusable native-weight \texttt{scratch} buffer.

During online inference, the resident \texttt{Draft model} proposes multi-step candidate tokens and layer-wise \texttt{Expert candidates}. The \texttt{Bounded Prefetch Planner} checks the \texttt{Sidecar cache} for each anticipated expert, enqueueing asynchronous H2D transfers on misses while skipping PCIe traffic on hits. Before a target layer executes, the \texttt{Target expert rebuilder} reads the cached sidecar and live \((Q,S)\) tensors in-place from \texttt{Draft W4} (R1, R2), reconstructs exact native weights into \texttt{scratch}, and invokes the unmodified vendor MLP; if target routing diverges from draft predictions, the runtime issues an immediate demand upload.

\subsection{Zero-Copy Active-Scale Representation}
\label{sec:representation}

\begin{figure}[!tb]
\centering
\includegraphics[width=\columnwidth]{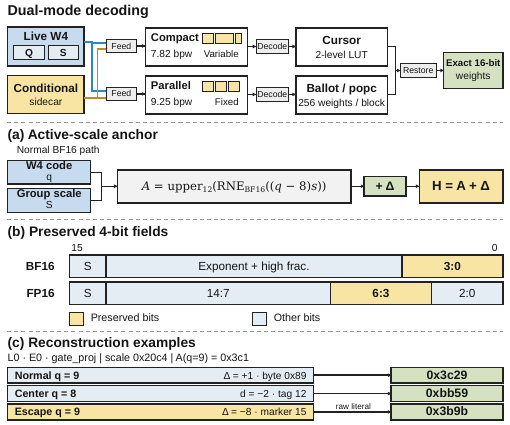}
\caption{\textbf{Active-scale representation and dual-mode decoding.}
Both layouts reconstruct weights from a conditional sidecar and the live W4 codes and scales \((Q,S)\). (a)~Deterministic group-scale magnitude anchor. (b)~Directly preserved 4-bit mantissa fields in BF16 (3:0) and FP16 (6:3). (c)~Audited Qwen3 layer-0 expert-0 (\texttt{gate\_proj}) reconstructions.}
\label{fig:codec}
\vspace{-3mm}
\end{figure}

\paragraph{Scale-anchored residual decomposition.}
Before any host-to-GPU transfer for expert \(e\), GPU memory already holds symmetric W4 codes \(q_i \in [0,15]\) and per-group FP16 scales \(s_{g(i)}\) at every weight coordinate \(i\). Because identical codes in different groups represent distinct magnitudes under \(x_i = (q_i - 8)s_{g(i)}\), \moesuika\ anchors each prediction to its active group scale (Figure~\ref{fig:codec}a). Across target floating-point types, each 16-bit native word \(W\) is partitioned into a 4-bit directly preserved mantissa field (\texttt{kept}: bits 3:0 in BF16, bits 6:3 in FP16; Figure~\ref{fig:codec}b) and a 12-bit complementary field (\texttt{rest}) predicted from \((q_i, s_{g(i)})\). Concretely, for a normal non-center BF16 weight (\(q_i \ne 8\)), \texttt{kept} is \(L = W \mathbin{\&} \texttt{0xF}\) and \texttt{rest} is \(H = W \gg 4\). Let \(A_{\mathrm{mag}}\) denote the upper 11-bit magnitude field obtained by rounding \(\lvert x_i \rvert\) to nearest-even in BF16, and let \(\sigma_i\) be the sign bit of \(x_i\) (accounting for signed scales), forming the 12-bit predicted upper anchor \(A = (\sigma_i \ll 11) \mid A_{\mathrm{mag}}\). On the matching-sign path, the sign bits cancel to leave a narrow integer residual:
\begin{equation}
  \Delta = H - A,
  \label{eq:residual}
\end{equation}
so whenever \(W\) lies near its scale-anchored prediction, the sidecar need only store small integer \(\Delta\) alongside \texttt{kept} (in FP16, \texttt{kept} holds bits 6:3---matching BF16's 7-bit mantissa boundary where bits 2:0 are zero-padded for normal BF16-origin weights---while \texttt{rest} packs bits 15:7 with 2:0 against the FP16 anchor).

\paragraph{Center-bin and exception completeness.}
Enforcing Equation~\ref{eq:exact} across all \(2^{16}\) bit patterns requires dedicated paths for two non-anchor cases. First, \emph{center codes (\(q_i = 8\))} predict \(x_i = 0\) for every scale, collapsing small positive and negative weights across multiple exponents into one bin; for these weights, the sidecar records target sign, mantissa, and the exponent offset \(d = e_W - e_s\) relative to the group scale (plus a code for \(\pm 0.0\)). Second, \emph{outliers and IEEE-754 specials}---including large rounding excursions, GPTQ sign flips~\cite{gptq}, subnormals, and non-finite values---take an explicit lossless escape path carrying verbatim target bits.

\paragraph{Layout-preserving backend aliasing.}
Quantized engines physically permute weights and scales in GPU memory, such as Marlin-packed GPTQ weights in groups of 128~\cite{marlin,gptq} or 32-weight \texttt{GGUF Q4\_0} blocks. Rather than reformatting the predictor online, our offline encoder applies each backend's coordinate-to-storage map \(\pi(i)\), allowing online restoration kernels to read live \((Q,S)\) buffers zero-copy without duplicating or mutating predictor state (R1).

\subsection{Dual-Mode GPU Sidecar Layouts}
\label{sec:codecs}

The two layouts encode the same active-scale residuals and recover the same native weights. They differ in how a GPU thread locates its next weight (Figure~\ref{fig:codec}, top). In the compact layout, the decoder reads the current codeword before it can locate the next one. In the parallel layout, each weight has a fixed main-byte address, with separate indices for center tags and escapes. Figure~\ref{fig:codec}c illustrates the parallel layout for three weights from a Qwen3 \texttt{gate\_proj} tensor.

\paragraph{Compact layout.}
The compact layout stores the retained 4-bit nibbles contiguously and encodes each 12-bit residual symbol using one of 16 canonical Huffman tables. The group scale \(s_{g(i)}\) determines the anchor \(A(q_i,s_{g(i)})\), and the code \(q_i\) selects the table. For \(q_i=8\), the residual symbol also carries the target sign. In-table residuals emit variable-length codewords: normal BF16 weight \texttt{0x3c29} (\(q=9, \Delta=+1\)) stores \texttt{kept} \(= \texttt{0x9}\) plus the short codeword for \(+1\), whereas rare outliers emit \(\mathrm{table}[q]\)'s escape symbol followed by raw 12-bit \texttt{rest} (e.g., \texttt{0x3b9b} at \(\Delta=-8\)). On the GPU, thread tiles start at stored tile bit-offsets; each lane advances a local bit cursor through a two-level shared-memory lookup table, adds \(\Delta\) to \(A\), and splices \texttt{kept} back into its target bit positions. This minimizes H2D bytes, but variable codeword lengths serialize per-lane cursor updates.

\paragraph{Parallel layout.}
The parallel layout assigns each weight in a 256-weight BF16 block a fixed one-byte slot in \texttt{main[256]}, allowing each lane to locate its weight directly. Variable-length data moves to two compact block-local streams---4-bit \texttt{center[]} tags and 16-bit \texttt{literal[]} escapes---entered via per-block header offsets \((C_0, X_0)\):
\begin{itemize}\setlength{\itemsep}{1pt}\setlength{\parskip}{0pt}\setlength{\topsep}{2pt}
\item \emph{Normal BF16 weights} (\(q \ne 8\), matching sign, \(\Delta \in [-7,7]\)) pack \(((\Delta + 7) \ll 4) \mid L\) into one main byte (e.g., \texttt{0x3c29} \(\rightarrow\) \texttt{0x89}), consuming zero auxiliary bits.
\item \emph{Center weights} (\(q = 8\), e.g., \texttt{0xbb59} at exponent \(-9\), \(d = -2\)) store sign and 7-bit mantissa in \texttt{main[i]} and append nibble tag \(d + 14 = 12\) to \texttt{center[]} (tags \(0\text{--}13\) cover \(d \in [-14,-1]\); tag \(14\) encodes \(\pm 0.0\); tag \(15\) marks an escape).
\item \emph{Outliers and specials} (e.g., \texttt{0x3b9b}, \(\Delta = -8\)) write escape marker \(15\) into the upper nibble (or center tag \(15\)) and append the verbatim 16-bit BF16 word to \texttt{literal[]}.
\end{itemize}

\begin{algorithm}[t]
\footnotesize
\DontPrintSemicolon

\caption{Warp-ballot restoration of a BF16 block}  %
\label{alg:warp}

\SetKwInOut{Input}{\textbf{Input}}
\SetKwInOut{Note}{\textbf{Note}}

\Input{256-weight BF16 block $b$; live $(Q_b, S_b)$; sidecar \texttt{main[256]}, \texttt{center[]}, \texttt{literal[]}; initial offsets $(C, X) \gets (C_0, X_0)$.}
\Note{$\textsc{LaneRank}(M, j) \equiv \texttt{\_\_popc}(M \mathbin{\&} ((1\texttt{u} \ll j) - 1))$ counts active lanes $< j$.}

\ForEach{quantization group $g$ overlapping block $b$}{
    Precompute 16 BF16 upper anchors $A_g[0..15]$ from $S_b[g]$\;
}

\For{round $r = 0$ \KwTo $7$ \textbf{across warp lanes} $j \in [0,31]$}{
    $i \gets 32r + j$;\quad $q \gets Q_b[\pi(i)]$;\quad $u \gets \texttt{main}[i]$\;
    $M_C \gets \texttt{\_\_ballot\_sync}(\texttt{FULL}, q = 8)$ \tcp*[r]{Stage 1: center}

    \If{$q = 8$}{
        $\mathit{tag} \gets \texttt{center}[C + \textsc{LaneRank}(M_C, j)]$\;
    }

    $\mathit{esc} \gets (q = 8) \mathrel{?} (\mathit{tag} = 15) : ((u \gg 4) = 15)$\;
    $M_X \gets \texttt{\_\_ballot\_sync}(\texttt{FULL}, \mathit{esc})$ \tcp*[r]{Stage 2: escapes}

    \uIf{$\mathit{esc}$}{
        $w \gets \texttt{literal}[X + \textsc{LaneRank}(M_X, j)]$\;
    }
    \uElseIf{$q = 8$}{
        $w \gets \textsc{RebuildCenter}(u, \mathit{tag}, S_b[g(i)])$\;
    }
    \Else{
        $w \gets ((A_{g(i)}[q] + ((u \gg 4) - 7)) \ll 4) \mid (u \mathbin{\&} \texttt{0xF})$\;
    }

    $\texttt{scratch}[i] \gets w$;\; $C \mathrel{+}= \texttt{\_\_popc}(M_C)$;\; $X \mathrel{+}= \texttt{\_\_popc}(M_X)$\;
}
\end{algorithm}

\paragraph{Two-stage warp-ballot restoration kernel.}
Algorithm~\ref{alg:warp} restores each 256-weight BF16 block in one warp over eight 32-lane SIMT rounds without inter-block dependencies. After precomputing the 16 group anchors \(A_g[0..15]\) in registers, every round executes two hardware warp votes: Stage~1 coalesces \texttt{center[]} reads across lanes with \(q=8\), and---because a center lane discovers an escape only after checking whether its fetched tag equals \(15\)---Stage~2 runs next to coalesce 16-bit \texttt{literal[]} reads across all escape lanes before writing native BF16 words in parallel.

\begin{figure}[!tb]
\centering
\includegraphics[width=\columnwidth]{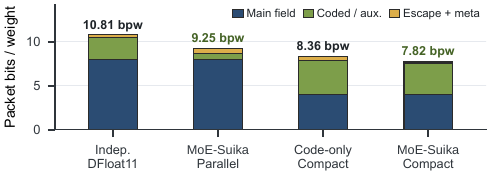}
\vspace{-6mm}
\caption{{Serialized expert payloads across the full Qwen3 expert bank.}
}
\label{fig:packet_bpw}
\vspace{-3mm}
\end{figure}

For a BF16 bank in the parallel layout of \(N\) weights with \(n_c\) center positions, \(n_e\) literal escapes (counting center escapes in both \(n_c\) and \(n_e\)), and \(B_m\) metadata bytes, the exact serialized rate is
\begin{equation}
  r_{\mathrm{parallel}} = 8 + 4n_c/N + 16n_e/N + 8B_m/N.
  \label{eq:fast_rate}
\end{equation}
Figure~\ref{fig:packet_bpw} compares serialized payload sizes across all 6,144 Qwen3 experts. Adding the group scales to the draft codes reduces the compact payload from 8.36 to 7.82 bits per target weight. This is 27.7\% smaller than DFloat11 at 10.81 bits per weight. The parallel layout uses 9.25 bits per weight: 8.00 for the main field, 0.72 for center tags, and 0.53 for escapes and metadata.

\subsection{Profile-Guided Single-Bank Specialization}
\label{sec:controller}

The compact layout reduces the bytes transferred on each miss. The parallel layout reduces restoration time on every invocation, but its wider slots leave room for fewer cached experts. At startup, \moesuika{} selects one layout using the measured PCIe bandwidth, restoration latency, and cache capacity remaining after KV allocation. It pins the selected bank in host memory.

\paragraph{Miss--restore service cost model.}
Let \(X \in \{C,P\}\) index the compact (\(C\)) and parallel (\(P\)) layouts. For layout \(X\), let \(b_X\) denote the mean payload per miss, \(h_X\) the demand hit rate, \(t_X\) the restoration latency, and \(B\) the link bandwidth. Under serialized service, per-invocation cost is \(t_X + (1 - h_X)b_X / B\), so the parallel layout has lower per-invocation cost when its restore speedup outweighs its extra miss traffic:
\begin{equation}
  B(t_C - t_P) > (1 - h_P)b_P - (1 - h_C)b_C.
  \label{eq:marginal}
\end{equation}
Both sides measure bytes per invocation. The right-hand penalty splits into larger payloads on shared misses, \((1 - h_C)(b_P - b_C)\), plus extra misses caused by the wider slots of the parallel layout, \((h_C - h_P)b_P\).

\paragraph{Capacity-aware startup probing and pinning.}
Equation~\ref{eq:marginal} characterizes when the two layouts cross over, yet cannot be evaluated directly at cold launch because future hit rates \((h_C, h_P)\) are unknown and probing both full banks would defeat single-bank loading. Instead, \moesuika\ uses a startup heuristic that compares estimated transfer time on misses with measured restoration time for the compact layout. At launch, the profiler counts the per-layer slots \(n_\ell\) remaining after reserving the trunk, \texttt{Draft W4}, static KV pools, tables, and \texttt{scratch}, estimating baseline hit share under a truncated \(\operatorname{Zipf}(1)\) prior over \(L\) layers of \(E\) experts:
\begin{align}
  G(k) = \sum_{i=1}^{k} 1/i, \quad G(0)=0, \quad
  \widehat{h}_0 = \frac{1}{L}\sum_{\ell=1}^{L} \frac{G(\min(n_\ell,E))}{G(E)}.
  \label{eq:hit}
\end{align}
A sub-second probe measures one representative expert's compact payload \(b_C\), warmed restore latency \(t_C\), and pinned H2D bandwidth \(B_{\mathrm{PCIe}}\) to form the dimensionless transfer-to-restore ratio
\begin{equation}
  R_{\mathrm{io}} = \frac{(1-\widehat{h}_0)b_C}{B_{\mathrm{PCIe}}\,t_C}.
  \label{eq:controller}
\end{equation}
A score of one means that, for the compact layout, estimated transfer time per expert invocation equals measured restoration time. At startup, \moesuika{} selects the compact layout when \(R_{\mathrm{io}}\geq 1\) and the parallel layout otherwise. It pins only the selected bank in host memory.  Longer contexts can change this decision by reducing the space available for cached experts. Section~\ref{sec:dual_mode_eval} evaluates selection accuracy, and Figure~\ref{fig:runtime} shows how longer contexts shift the preferred layout from parallel to compact.

\section{Implementation}
\label{sec:runtime}

In both the PyTorch/Marlin and native C++/\texttt{llama.cpp} backends, a cache miss fetches a sidecar, and each invocation restores native weights into scratch for the target MLP. These two buffers have different lifetimes. The runtime can reuse the sidecar slot as soon as restoration finishes, even while the MLP is still reading the restored weights. It can reuse the scratch slice only after that read completes.

\paragraph{Transient native materialization.}
When consecutive experts \(e\) and \(f\) map to the same slot, the copy stream uploads \(e\)'s exact packet bytes and records \texttt{slot\_ready}; on the compute stream, the restore kernel waits on \texttt{slot\_ready}, materializes \(e\) into a \texttt{scratch} slice, and records \texttt{slot\_free} before the unmodified vendor MLP consumes \texttt{scratch} and records \texttt{mlp\_done}. Because \texttt{slot\_free} fires as soon as restoration finishes reading \(e\)'s sidecar, the copy stream can immediately overwrite that slot with \(f\) while the MLP is still computing with \(e\). Conversely, any subsequent restoration targeting the same \texttt{scratch} slice waits on \texttt{mlp\_done} after the MLP's final read completes, preventing in-use native weights from being overwritten across the pre-accounted ring of \(K_{\mathrm{buf}} \in \{1, 4\}\) scratch slices (9--36\,MiB on Qwen3).

\paragraph{Bounded lookahead prefetch and \(O(1)\) slot cache.}
During verification, each needed expert is a \emph{resident hit} (no wait), an \emph{in-flight prefetch} (waiting on \texttt{slot\_ready}), or a \emph{demand miss} (issuing an immediate upload). Within each layer's lookahead window, the prefetch planner deduplicates candidate IDs and caps in-flight H2D bytes so speculative traffic never starves demand misses. Because compact sidecars fit thousands of uniform-stride slots in GPU memory, each layer tracks residency with an \(O(1)\) hash-indexed doubly linked LRU table. Resident hits execute first to hide in-flight uploads, while outputs accumulate in canonical router order to preserve deterministic floating-point reductions.

\begin{figure}[!tb]
\centering
\includegraphics[width=0.96\columnwidth]{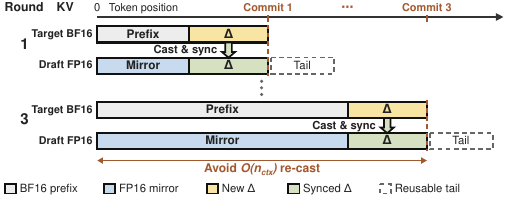}
\caption{\textbf{Incremental mixed-precision draft KV mirroring.}
Each verification round casts and syncs only the \(m\) newly committed BF16 KV positions (\(\Delta\)) into the pre-allocated FP16 draft mirror after \(n_{\mathrm{ctx}}\), avoiding \(O(n_{\mathrm{ctx}})\) re-casting while reusing the provisional tail.}
\label{fig:kv_mirror}
\end{figure}

\paragraph{Incremental mixed-precision KV mirroring.}
In our mixed-precision deployment, target attention stores BF16 KV states whereas draft attention consumes an FP16 mirror. Re-casting the entire committed prefix \(n_{\mathrm{ctx}}\) every round would incur \(O(n_{\mathrm{ctx}})\) device-memory traffic. Instead, \moesuika\ pre-allocates an accounted FP16 draft mirror (96\,KiB per token at batch~1 on Qwen3) paired with a reusable provisional tail (Figure~\ref{fig:kv_mirror}): when verification commits \(m\) new positions, a fused kernel casts and appends only those \(m\) positions in \(O(m)\) time and crops rejected tail entries in-place.

\paragraph{Multi-backend integration and verification.}
Cross-backend exactness hinges on matching \((Q,S)\) coordinates at every \((\text{layer}, \text{expert}, \text{projection}, i)\). In PyTorch/Marlin, the encoder applies the verified Marlin packing permutation for group-128 GPTQ while CUDA kernels alias the live repacked tensors; in C++/\texttt{llama.cpp}, \texttt{ggml-cuda} kernels directly index 32-weight \texttt{GGUF Q4\_0} blocks. Supporting another backend packing layout requires only updating its address map $\pi(i)$. Offline readback checks bit-exact equality across all encoded experts, and online single-token and batched runs are verified against native operators (Table~\ref{tab:verification}).

\section{Evaluation}
\label{sec:evaluation}

\subsection{Experimental Setup}
\label{sec:methodology}

\begin{figure*}[t]
\centering
\includegraphics[width=.96\textwidth]{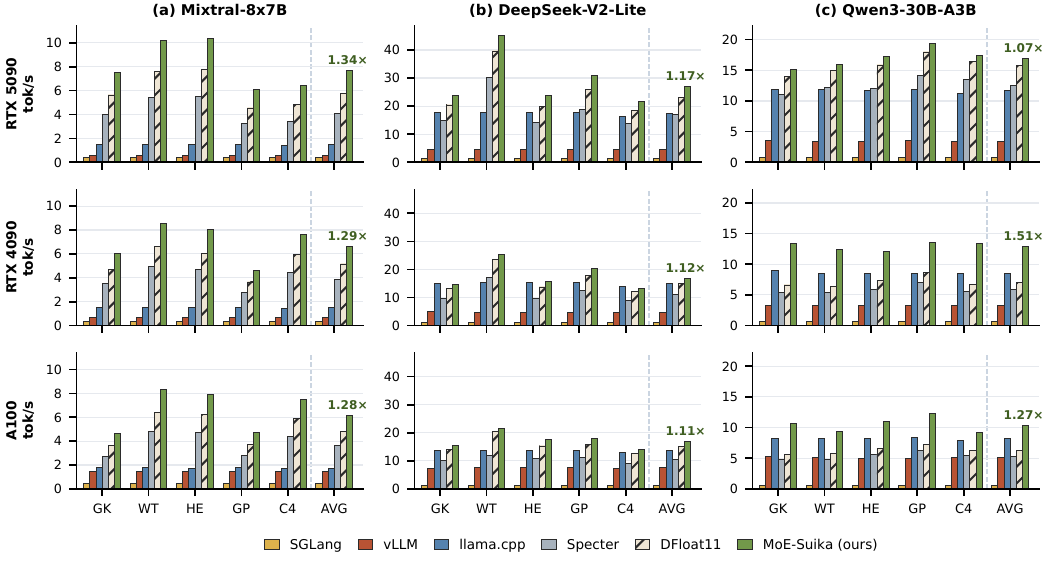}
\vspace{-3mm}
\caption{\textbf{Complete-request throughput across three MoE models and three GPUs.}
Labels above \texttt{AVG} compare against the fastest baseline in each panel. For Mixtral on the RTX~4090, all methods used one 48\,GiB card capped at 32,607\,MiB.}%
\label{fig:e2e}
\end{figure*}

\begin{table}[!tb]
\centering\scriptsize
\setlength{\tabcolsep}{3.0pt}
\renewcommand{\arraystretch}{0.96}
\caption{{Evaluated GPU platforms.}
}
\label{tab:hardware}
\begin{tabular}{@{}lll@{}}
\toprule
GPU (Arch) & Host & Link (H2D BW) \\
\midrule
RTX 5090 (SM120) & i9-14900KF (1$\times$32\,GiB) & Gen5 $\times$16 (22.4\,GiB/s) \\
RTX 4090 (SM89) & 2$\times$ Xeon (4$\times$, 251\,GiB RAM) & Gen4 $\times$16 (23.4\,GiB/s/GPU) \\
A100 40\,GiB (SM80) & 2$\times$ Xeon (1$\times$40\,GiB) & Gen4 $\times$16 (23.5\,GiB/s) \\
\bottomrule
\end{tabular}
\end{table}

\begin{table}[!tb]
\centering\scriptsize
\setlength{\tabcolsep}{3.2pt}
\renewcommand{\arraystretch}{1.0}
\caption{\textbf{Routed expert sizes and single-expert transfer times.}
$L$ is the number of MoE layers, $E$ the routed experts per layer, and
$k$ the active routed experts per token. H2D times use measured bandwidths
of 6.65 and 22.4\,GiB/s on the $\times4$ and $\times16$ links, respectively.}
\label{tab:models}
\begin{tabular*}{\columnwidth}{@{\extracolsep{\fill}}lcccc@{}}
\toprule
Model & $L\times E$ ($k$) & \shortstack{Expert\\(MiB)}
      & \shortstack{Bank\\(GiB)} & \shortstack{H2D (ms)\\$\times4$ / $\times16$} \\
\midrule
Mixtral-8x7B     & $32\times8$ (2)   & 336.0 & 84.0 & 49.3 / 14.6 \\
DeepSeek-V2-Lite & $26\times64$ (6)  &  16.5 & 26.8 &  2.4 / 0.7  \\
Qwen3-30B-A3B    & $48\times128$ (8) &   9.0 & 54.0 &  1.3 / 0.4  \\
\bottomrule
\end{tabular*}
\end{table}

\paragraph{Platforms and models.}
We evaluate Mixtral-8x7B~\cite{jiang2024mixtral}, DeepSeek-V2-Lite~\cite{deepseek2024v2}, and Qwen3-30B-A3B~\cite{yang2025qwen3}. Table~\ref{tab:models} summarizes their routed expert banks at native 16-bit precision. For DeepSeek-V2-Lite, shared experts remain on the GPU~\cite{dai2024deepseekmoe,deepseek2024v2}. Table~\ref{tab:hardware} lists our three GPU platforms: RTX~5090 (SM120), an RTX~4090 server (SM89, two 24\,GiB and two 48\,GiB cards, 251\,GiB host DRAM, 93.6\,GiB/s aggregate H2D), and server A100 40\,GiB (SM80). To isolate host-to-device bandwidth as a controlled variable while holding GPU compute fixed, we additionally restrict the RTX~5090's PCIe link to Gen4 $\times$4 (6.65\,GiB/s) in our bandwidth-sensitivity experiments.

\paragraph{Baselines.}
We compare \moesuika{} with three standalone serving engines under matched GPU memory caps: \texttt{vLLM}~\cite{pagedattention}, \texttt{SGLang}~\cite{zheng2024sglang}, and \texttt{llama.cpp} with CUDA offloading. To isolate the effect of expert representation, we also compare configurations within the same lookahead runtime. Specter uses uncompressed native experts, Specter with DFloat11~\cite{dfloat} compresses experts independently, and an independent parallel layout serves as the fixed-stride control in Table~\ref{tab:2x2_ablation}. For each configuration, we size the expert cache from the same NVML budget after accounting for the model trunk, resident predictor, static KV pools, decoding tables, and restoration scratch as applicable.

\paragraph{Datasets.}
We use GSM8K (GK), WikiText-2 (WT), HumanEval (HE), GPQA (GP), and AllenAI C4 (C4). Request timing includes prefill and decoding but excludes model loading and warmup. Controlled tests use stratified prompts, and long-context tests use C4 documents up to 32K tokens.

\subsection{End-to-End Performance}
\label{sec:e2e}

Each panel in Figure~\ref{fig:e2e} reports throughput for one model on one GPU under a common memory budget. We compute \texttt{AVG} by dividing total committed tokens by total request wall time across all runs. Across the nine configurations, \moesuika{} achieves \(1.07\times\)--\(1.51\times\) the aggregate throughput of the fastest baseline in each panel.

The gains are most pronounced in two settings. When expert transfers dominate, reducing the payload of each miss directly improves throughput. On Mixtral, where a native expert occupies 336\,MiB, \moesuika{} reaches 7.72\,tok/s on the RTX~5090, \(1.34\times\) the throughput of Specter with DFloat11 compression. The gain persists on the RTX~4090 and A100 (\(1.29\times\) and \(1.28\times\), respectively). On DeepSeek, the improvement over the same baseline ranges from \(1.11\times\) to \(1.17\times\). The largest gains occur under tight memory caps: on Qwen3, \moesuika{}'s native C++ backend raises throughput over stock \texttt{llama.cpp} from 8.58 to 12.96\,tok/s on the RTX~4090 at 24\,GiB (\(1.51\times\)) and from 8.21 to 10.42\,tok/s on the A100 at a 22\,GiB cap (\(1.27\times\)); same-runtime PyTorch sweeps across \mbox{22--40}\,GiB appear in \S\ref{sec:ablation_sharing}--\S\ref{sec:dual_mode_eval}. Even at 32\,GiB on the RTX~5090, where high residency narrows transfer stalls, \moesuika{}'s parallel layout still outperforms Specter with DFloat11 (16.90 vs.\ 15.74\,tok/s, \(1.07\times\)). Across these deployments, \moesuika{} improves complete-request throughput both when large experts are costly to transfer and when a tight device budget limits expert residency.

\subsection{Efficacy of Predictor-Conditioned Compression}
\label{sec:ablation_sharing}

\begin{figure}[t]
\centering
\includegraphics[width=\columnwidth]{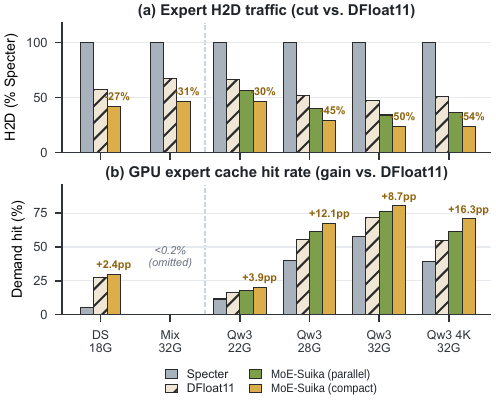}
\vspace{-6mm}
\caption{\textbf{Expert transfers and cache residency in the shared A100 runtime.}
(a)~Expert H2D bytes per committed token, normalized to Specter. Labels give the compact layout's reduction relative to DFloat11.
(b)~Demand hit rate. Labels give the gain over DFloat11 in percentage points. At 32\,GiB, Mixtral's hit rate is below 0.2\% for every layout.}
\label{fig:h2d_hit}
\vspace{-3mm}
\end{figure}

\begin{figure*}[t]
\centering
\figwide{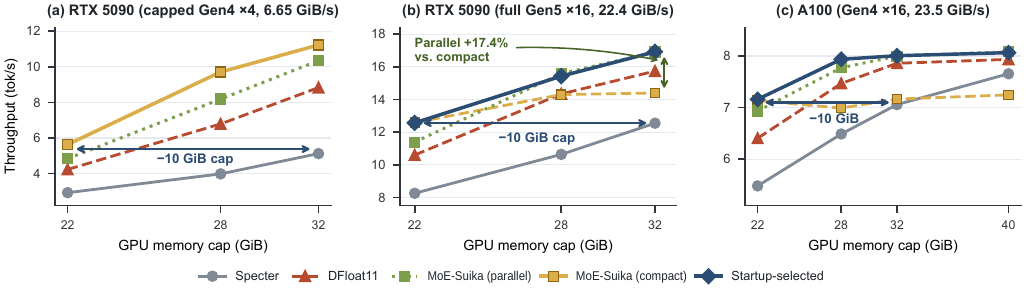}
\vspace{-6mm}
\caption{Qwen3-30B-A3B throughput across GPU memory budgets. Blue diamonds in (b) and (c) show live startup selection.}
\label{fig:frontier}
\vspace{-3mm}
\end{figure*}

\begin{table}[!tb]
\centering\scriptsize
\setlength{\tabcolsep}{3.5pt}
\renewcommand{\arraystretch}{1.0}
\caption{\textbf{Expert representation size, restoration latency, and serving throughput on Qwen3-30B-A3B.}
Restore gives median latency per expert on A100 / 5090. Within each throughput pair, the first value is for the regular workload at 22\,GiB and the second for the 4K-context workload at 32\,GiB.}
\label{tab:2x2_ablation}
\begin{tabular}{@{}lcccc@{}}
\toprule
Format & \bpw{} & Restore ($\mu$s) & A100 (tok/s) & 5090 (tok/s) \\
\midrule
\texttt{DFloat11}
  & 10.81 & 43.9 / 22.27 & 6.41 / 4.02 & 10.47 / 5.87 \\
\texttt{Independent (parallel)}
  & 11.63 & \textbf{13.6 / 6.58} & 6.31 / 3.73 & 9.75 / 5.30 \\
\moesuika{} (compact)
  & \textbf{7.82} & 72.9 / 49.05 & \textbf{7.14} / 3.54 & \textbf{12.47} / 6.57 \\
\moesuika{} (parallel)
  & 9.25 & 29.0 / 10.83 & 6.93 / \textbf{4.31} & 11.25 / \textbf{7.01} \\
\midrule
\multicolumn{3}{@{}l}{Parallel ratio (conditioned / independent)}
  & \textbf{1.10$\times$ / 1.16$\times$}
  & \textbf{1.15$\times$ / 1.32$\times$} \\
\bottomrule
\end{tabular}
\end{table}

To measure how predictor conditioning affects expert transfers and cache residency, we vary the expert representation within the same A100 runtime while holding routing lookahead, verification, LRU eviction, and prefetching fixed. Figure~\ref{fig:h2d_hit}a reports expert H2D bytes per committed token, normalized to uncompressed Specter. The labels above the bars give the additional traffic reduction of the compact \moesuika{} layout relative to DFloat11. Across the six configurations, this reduction ranges from 27\% to 54\%. Figure~\ref{fig:h2d_hit}b shows why the reduction can exceed the savings on an individual transfer: smaller payloads also allow more experts to stay resident. On Qwen3 with a 32\,GiB cap and a 4K context, the demand hit rate rises by 16.3 percentage points over DFloat11, and expert H2D bytes per committed token fall by 54\%. Conditioning thus reduces both the bytes transferred on a miss and the frequency of misses.

To isolate the contribution of the predictor within a single layout, we compare two fixed-stride implementations that use the same warp-ballot decoder structure. One encodes weights independently, while the other uses the resident codes and scales \((Q,S)\). Table~\ref{tab:2x2_ablation} reports results across all 6,144 Qwen3 experts. Conditioning reduces the payload from 11.63 to 9.25\,bpw and increases A100 restoration latency from 13.6 to 29.0\,$\mu$s per expert. Across the four A100 and RTX~5090 settings, the conditioned layout delivers \(1.10\times\)--\(1.32\times\) the complete-request throughput of its independent counterpart. The savings in expert traffic therefore outweigh the additional restoration time in all four settings.

We vary lookahead depth on Mixtral (8/16/32), DeepSeek (8/16/24), and Qwen3 (4/6/8/12). For each depth, the paired 95\% confidence interval for the throughput ratio of \moesuika{} to same-runtime DFloat11 lies above 1.0 ($n=10$ per setting).

\subsection{Dual-Mode Restoration and Runtime Specialization}
\label{sec:dual_mode_eval}
\label{sec:frontier_eval}

\begin{figure}[!tb]
\centering
\includegraphics[width=\columnwidth]{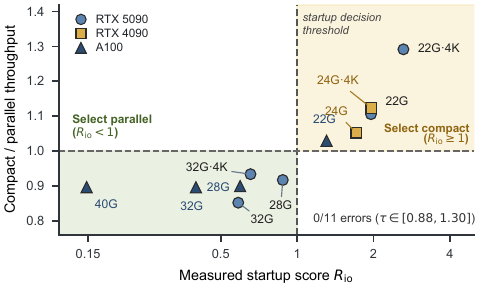}
\vspace{-6mm}
\caption{\textbf{Layout classification accuracy of the startup profiler.} The analytical metric $R_{io}$ achieves 100\% selection accuracy across 11 Qwen3 deployments.}
\label{fig:selection}
\vspace{-3mm}
\end{figure}

\begin{figure}[!tb]
\centering
\includegraphics[width=\columnwidth]{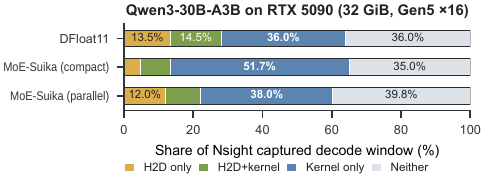}
\vspace{-6mm}
\caption{\textbf{Nsight Systems timeline breakdown for Qwen3-30B-A3B on RTX~5090 (32\,GiB, Gen5 $\times$16).}
The categories partition the captured decode window. \texttt{Kernel only} denotes kernel execution without an overlapping H2D transfer. \texttt{Neither} denotes intervals with no recorded kernel or H2D activity.}
\label{fig:nsight}
\vspace{-3mm}
\end{figure}

\paragraph{When does the preferred layout change?}
We run Qwen3-30B-A3B in our PyTorch runtime with each layout fixed and vary the GPU memory cap. Figure~\ref{fig:frontier} reports complete-request throughput. Within each panel, compare the two layouts at the same cap; across the two RTX~5090 panels, restricting the PCIe link from Gen5 $\times$16 to Gen4 $\times$4 isolates transfer bandwidth while holding the GPU fixed. Under the restricted Gen4 $\times$4 link, the compact layout leads throughout the 22--32\,GiB sweep because each cache miss requires a transfer over the narrow link. At full Gen5 $\times$16 bandwidth and on A100, the parallel layout takes the lead above 28\,GiB. At 32\,GiB on the unrestricted RTX~5090, it delivers 17.4\% more throughput than the compact layout. As more experts fit in the cache, fewer invocations require a transfer, while every invocation still incurs restoration. Across all three sweeps, \moesuika{} at 22\,GiB matches or exceeds the throughput of uncompressed Specter at 32\,GiB.

\paragraph{Startup selection accuracy.}
We compare the startup choice with the faster of the two measured layouts across 11 Qwen3 deployments on three GPUs. In Figure~\ref{fig:selection}, the horizontal axis is the startup score \(R_{\mathrm{io}}\), and the vertical axis is compact-layout throughput divided by parallel-layout throughput. A ratio above one means the compact layout was faster. At the default threshold of one, the selector chooses the measured winner in all 11 deployments. Every threshold in \([0.88,1.30]\) yields the same decisions on these measurements. At the seven live points in Figure~\ref{fig:frontier}b--c, startup-selected throughput was at most 1.1\% below that of the faster fixed layout.

\paragraph{Transfer and compute time.}
To explain why the preferred layout flips at high bandwidth, Figure~\ref{fig:nsight} breaks down Nsight Systems decode windows for Qwen3-30B-A3B on RTX~5090 at 32\,GiB (Gen5 $\times$16) into H2D transfers alone, GPU kernels alone, overlapped transfers and kernels, and non-GPU-active intervals. Compared with DFloat11, the compact layout shrinks H2D-only time from 13.5\% to 4.8\% but pushes the kernel-only share to 51.7\%. Switching to the parallel layout cuts the kernel-only share down to 38.0\%, explaining its throughput advantage at 32\,GiB. By contrast, under the restricted Gen4 $\times$4 link (or on Mixtral, where H2D-only time remains 55.8\%--84.5\% on both links), transfers dominate and the compact layout stays ahead.

\subsection{Memory Efficiency and Scalability}
\label{sec:memory_scale_eval}
\label{sec:external_eval}

\begin{figure*}[!t]
\centering
\begin{minipage}[t]{\dimexpr(\textwidth-\columnsep)/2\relax}
  \vspace{0pt}
  \centering
  \includegraphics[width=\linewidth]{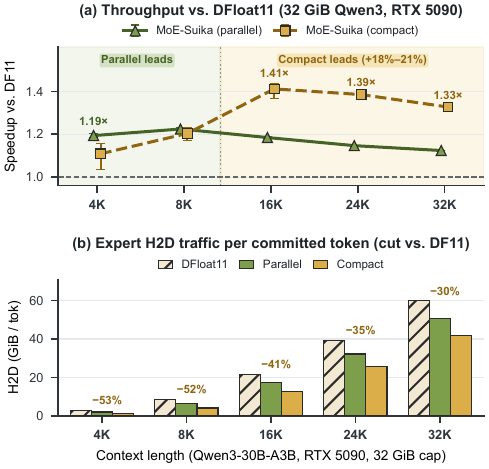}
  \vspace{-2mm}
  \caption{\textbf{Effect of context length on layout choice for Qwen3-30B-A3B on RTX~5090 (32\,GiB cap).}
  (a)~Complete-request throughput of both layouts relative to DFloat11 from 4K to 32K tokens (paired 95\% confidence intervals).
  (b)~Expert H2D traffic per committed token; labels show the compact layout's reduction relative to DFloat11.}
  \label{fig:runtime}
\end{minipage}\hfill%
\begin{minipage}[t]{\dimexpr(\textwidth-\columnsep)/2\relax}
  \vspace{0pt}
  \centering
  \includegraphics[width=\linewidth]{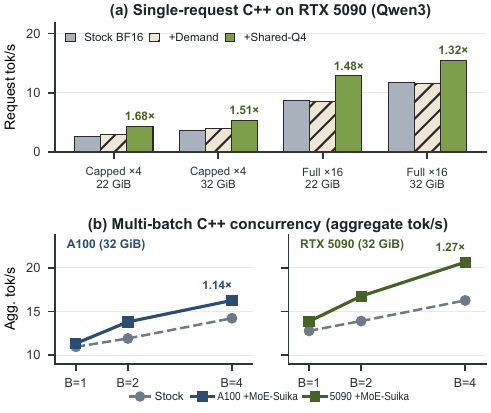}
  \vspace{-6mm}
  \caption{\textbf{Native C++ inference on Qwen3-30B-A3B.}
  (a)~Single-request throughput on RTX~5090 across PCIe link
  widths and GPU memory caps. (b)~Aggregate throughput at one,
  two, and four concurrent requests on 32\,GiB A100 and RTX~5090
  deployments.}
  \label{fig:cpp_batch}
\end{minipage}
\end{figure*}

\paragraph{Long-context scaling.}
We test whether the loss of expert-cache capacity at long contexts (Figure~\ref{fig:memory}) reverses which layout wins on the same GPU and link. Holding the Qwen3-30B-A3B device budget at 32\,GiB on the RTX~5090, we scale context length from 4K to 32K tokens with matched expert-pool budgets across all configurations. As compact residency shrinks from 2,423 to 423 slots, the demand hit rate drops from 70.8\% to 12.5\%.

Figure~\ref{fig:runtime}a shows the resulting crossover. At 4K, high residency keeps transfer stalls small and the parallel layout leads compact by 7.7\% ($1.19\times$ vs.\ $1.11\times$ over DFloat11). By 8K the two layouts converge, and from 16K to 32K the compact layout overtakes parallel by 18.1\%--20.8\% ($1.33\times$--$1.41\times$ over DFloat11). Figure~\ref{fig:runtime}b explains why: as context grows from 4K to 32K, expert H2D traffic under DFloat11 surges from 2.8 to 59.8\,GiB per committed token, whereas the compact layout cuts H2D traffic by 30\%--53\% across all five lengths (saving 18.1\,GiB/tok over DFloat11 and 8.8\,GiB/tok over parallel at 32K). Thus, even with the same GPU and PCIe link, longer contexts reverse the preferred layout by eroding expert residency.

\paragraph{C++ portability and multi-request concurrency.}
Figure~\ref{fig:cpp_batch}a evaluates single-request CLI inference on RTX~5090 across three \texttt{llama.cpp} configurations: uncompressed \texttt{Stock BF16} offloading, \texttt{+Demand} (conditional compression without speculative lookahead), and full \moesuika{} (\texttt{+Shared-Q4}, reusing resident \texttt{Q4\_0} blocks for both restoration and multi-step prefetch). While compressed demand fetching alone improves narrow-link throughput, pairing it with shared-\texttt{Q4\_0} lookahead delivers \(1.32\times\)--\(1.68\times\) the throughput of stock \texttt{llama.cpp} across all four link and budget settings (e.g., \(1.68\times\) on capped \(\times4\) and \(1.48\times\) on full \(\times16\) at 22\,GiB).

Figure~\ref{fig:cpp_batch}b evaluates multi-request concurrency (\(B \in \{1,2,4\}\)) in the multi-batch server harness under a 32\,GiB cap, which pre-allocates concurrent KV and scheduling slots across requests. As higher concurrency intensifies expert transfer contention, \moesuika{}'s aggregate speedup widens from \(B=1\) to \(B=4\), reaching \(1.14\times\) over stock \texttt{llama.cpp} on A100 and \(1.27\times\) on RTX~5090.

\begin{figure}[!hb]
\centering
\includegraphics[width=\columnwidth]{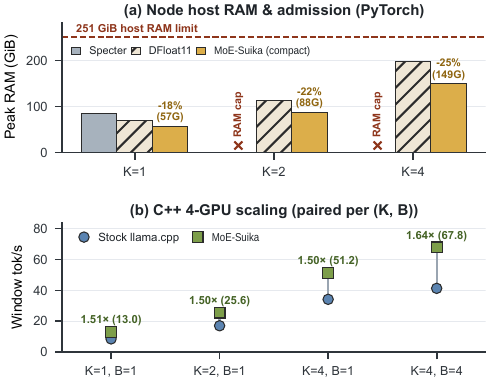}
\vspace{-6mm}
\caption{\textbf{Host memory and multi-GPU throughput for
Qwen3 on a four-GPU RTX~4090 server.}
(a)~Peak host RAM for \(K\) PyTorch workers. The dashed line marks
the 251\,GiB host capacity.
(b)~Aggregate C++ throughput over a common measurement window
for \(K\) GPU workers and per-worker batch size \(B\).}
\label{fig:4090_scaling}
\vspace{-3mm}
\end{figure}

\paragraph{Host memory and multi-GPU scaling.}
We first measure how many GPU workers fit on a single host when each worker pins its own expert bank. The server has four RTX~4090 GPUs, a 24\,GiB device budget per worker, and 251\,GiB of host RAM. Figure~\ref{fig:4090_scaling}a plots peak node RAM as the number of PyTorch workers \(K\) increases. With uncompressed Qwen3 experts, Specter fails NUMA-local memory admission on socket~0 at \(K=2\) and exceeds the 251\,GiB node capacity at \(K=4\). With the compact layout, \moesuika{} runs all four workers using 149\,GiB of peak host RAM, 49\,GiB less than DFloat11. PyTorch throughput rises from 7.6\,tok/s with one worker to 30.3\,tok/s with four. Reducing the pinned bank size therefore allows all four GPUs to serve requests within the host memory budget.

We then measure aggregate throughput on the native C++ backend. Figure~\ref{fig:4090_scaling}b compares \moesuika{} with stock \texttt{llama.cpp} at the same worker count \(K\) and per-worker batch size \(B\). We count tokens from all workers over a common measurement window. At \(B=1\), throughput rises from 13.0\,tok/s on one GPU to 25.6 on two and 51.2 on four. At \(K=4\) and \(B=4\), \moesuika{} reaches 67.8\,tok/s, or \(1.64\times\) the throughput of stock \texttt{llama.cpp}, with 59\% less H2D traffic.

\subsection{Exactness and System Overheads}
\label{sec:sensitivity_eval}

\begin{table}[t]
\centering
\caption{\textbf{Per-model verification, restoration overhead, and H2D traffic reduction.}
Restore is the median time to restore one compact-layout expert on A100.
Scratch is per active slot. H2D cut is the reduction in expert bytes
transferred per committed token relative to DFloat11 on A100.
For Qwen3, we report the regular workload at the 32\,GiB cap.}
\label{tab:verification}
\small
\setlength{\tabcolsep}{2pt}
\begin{tabular*}{\columnwidth}{@{\extracolsep{\fill}}lrrrr@{}}
\toprule
Model & \shortstack[r]{Exact\\experts}
      & \shortstack[r]{Restore\\($\mu$s)}
      & \shortstack[r]{Scratch\\(MiB)}
      & \shortstack[r]{H2D\\cut} \\
\midrule
Mixtral-8x7B     & 256/256     & 1,915 & 336.0 & 31\% \\
DeepSeek-V2-Lite & 1,664/1,664 &  86.5 &  16.5 & 27\% \\
Qwen3-30B-A3B    & 6,144/6,144 &  72.9 &   9.0 & 50\% \\
\bottomrule
\end{tabular*}
\end{table}

\paragraph{Exactness verification.}
CPU and GPU readbacks match all 8,064 native routed experts bit for bit (Table~\ref{tab:verification}). Output tokens match the native reference on over 4,200 PyTorch trajectories, 40 C++ demand-only runs, and 45 C++ batched runs. We also ran 10 paired tests per setting: 512-token generation on each of the A100 and RTX~5090, and sampling at $T=0.6$ and $0.8$ on the RTX~5090. Each pair differed only in expert representation, with identical lookahead depth, speculative schedule, and random draws. Tokens, acceptance counts, and commit boundaries matched in every pair.

\paragraph{Runtime overheads.}
At startup, \moesuika{} runs a sub-second probe to select a layout and pins one expert bank. During serving on RTX~5090, restoring one expert takes 10.3--10.8\,$\mu$s (parallel) or 47.4--49.1\,$\mu$s (compact), reusing a native scratch ring of 9\,MiB (1 slot) to 36\,MiB (4 slots) on Qwen3.

\paragraph{KV synchronization traffic.}
As Figure~\ref{fig:kv_mirror} illustrates, committing \(m\) new tokens casts and appends only those \(m\) positions to the draft's FP16 KV mirror rather than recasting the full prefix. On 4K-context Qwen3, incremental updates cut cumulative draft-mirror writes from 464.4\,GiB to 3.75\,GiB (\(123.9\times\)).

\section{Related Work}
\label{sec:related}

\textbf{MoE offloading and route lookahead.}
Expert caches use different signals to decide what to fetch. Pre-gated MoE looks one layer ahead~\cite{pregated}, MoE-Infinity exploits cross-layer activation patterns~\cite{moeinfinity}, and ProMoE and Fate predict upcoming expert use from intermediate activations and adjacent-layer gate inputs, respectively~\cite{song2025promoe,fang2026fate}.
MoE-APEX executes selected cache-miss experts at lower precision~\cite{tang2026moeapex}.
EdgeMoE fetches active experts from external storage on mobile devices~\cite{yi2025edgemoe}.
Fiddler and DAOP execute selected experts on the CPU~\cite{fiddler,zhang2025daop}, while MoE-Lightning and Klotski pipeline transfers and computation across batches~\cite{cao2025moelightning,fang2025klotski}.
In distributed serving, Director uses a cascaded predictor or a low-bit replica to guide expert placement across GPUs~\cite{liu2026director}.

Speculative decoding~\cite{leviathan,chen} extends the prefetch window across candidate tokens. SpecMoEOff uses an EAGLE drafter~\cite{specmoeoff,eagle}, Specter uses an aligned quantized draft~\cite{specter}, and SP-MoE uses draft--target correspondence to prefetch experts ahead of verification~\cite{chen2026spmoe}. Feature-based heads and multi-token prediction offer other drafting choices~\cite{eagle,eagle3,deepseekv3}, while CCAMoE couples prediction to the cached expert set~\cite{ccamoe}. \moesuika\ also reuses the draft to restore expert weights.

\textbf{Lossless weight compression.}
DFloat11, ZipNN, NeuZip, and tile-aligned ANS compress native weight tensors~\cite{dfloat,zipnn,neuzip,shannon}. ZipMoE combines lossless expert compression with cache-affinity scheduling~\cite{zipmoe}. On sampled Qwen3 experts, \moesuika{}'s conditional sidecars serialize to 8.04 bpw versus 11.00 bpw for ZipMoE's standalone Zstd compression, cutting per-miss transfer payloads by 27\%. Conditional lossless coding from a lossy reconstruction has been studied~\cite{mentzer}.

\textbf{Nested and shared precision representations.}
Any-Precision LLM~\cite{anyprecision} overlays integer bitplanes from a single quantization pass; QSpec~\cite{qspec} shares quantized views and KV state; BitNest~\cite{bitnest} refines a W4 base into a W8 quantized target; and SPEQ~\cite{speq} shares bit-level prefixes across custom floating-point formats (FP4/BSFP) during speculative verification. Unlike SPEQ's custom bit-aligned floating-point formats or BitNest's W8 target, \moesuika\ operates directly on existing integer W4 formats (Marlin group-128 GPTQ and \texttt{GGUF Q4\_0} group-32) whose bits do not align with IEEE BF16/FP16 fields, recovering unmodified native 16-bit target weight bits exactly.

\section{Conclusion}
\label{sec:conclusion}
\moesuika{} reuses quantized draft weights to restore native experts bit for bit. A startup probe selects a layout that balances transfer and restoration costs. Across six A100 configurations, the compact layout reduced expert H2D bytes per committed token by 27\%--54\% relative to DFloat11. Across nine model--GPU combinations, \moesuika{} achieved $1.07\times$--$1.51\times$ the complete-request throughput of the fastest baseline in each comparison.

\clearpage
\bibliographystyle{plain}
\bibliography{moe-suika-references}

\end{document}